\pdfoutput=1
\documentclass[11pt]{article}

\usepackage[preprint]{acl}

\usepackage{times}
\usepackage{latexsym}
\usepackage[T1]{fontenc}
\usepackage[utf8]{inputenc}
\usepackage{microtype}
\usepackage{inconsolata}
\usepackage{graphicx}

\usepackage{xcolor}
\usepackage{url}

\title{FiT-QA: A Crop-Calendar Visual Question Answering Resource\\
for Agricultural Document Understanding}

\author{
Kosuke Takahashi\textsuperscript{1},
Hayato Aida\textsuperscript{1},
Kazuki Miyawaki\textsuperscript{2},
Sumire Nakagawa\textsuperscript{2},
Yasutomo Kimura\textsuperscript{2},\\
\bfseries Kazuma Kadowaki\textsuperscript{3},
Akio Kobayashi\textsuperscript{4},
Masahiro Otomo\textsuperscript{4},
Junichi Ishihara\textsuperscript{4},
Kenta Baba\textsuperscript{4}\\
{\normalfont \textsuperscript{1}Stockmark Inc.\quad
\textsuperscript{2}Otaru University of Commerce\quad
\textsuperscript{3}The Japan Research Institute, Limited}\\
{\normalfont \textsuperscript{4}National Agriculture and Food Research Organization (NARO)}\\
{\normalfont\small \texttt{\{kosuke.takahashi, hayato.aida\}@stockmark.co.jp}}\\
{\normalfont\small \texttt{\{g1202336107, g1202526807\}@edu.otaru-uc.ac.jp}\quad
\texttt{kimura@res.otaru-uc.ac.jp}}\\
{\normalfont\small \texttt{kadowaki.kazuma@jri.co.jp}}\\
{\normalfont\small \texttt{\{akio.kobayashi, ohtomo.masahiro841, ishihara.junichi964, baba.kenta285\}@naro.go.jp}}
}

\begin{document}
\maketitle

\begin{abstract}
Crop calendars are central to agricultural planning, but they are difficult for visual document QA because tables, figures, notes, and time-dependent operations are densely combined on a page. We present FiT-QA (Figures and Tables Question Answering), an image-grounded visual question answering resource for crop calendars. FiT-QA is designed to make two aspects of agricultural document understanding explicit: localized reading and integrated reasoning. It contains (1) easy-QA, where automatically generated QA pairs are manually edited and verified to balance scale and quality, and (2) difficult-QA, where QA pairs are manually authored from scratch to require multi-region reasoning. The dataset includes 1,941 Japanese QA pairs over 655 page images from 609 crop-calendar documents, with evidence regions for each item. Human evaluation of three strong VLMs reveals a consistent difficulty gap: mean scores are 0.861--0.909 on easy-QA but only 0.388--0.629 on difficult-QA. Further analysis identifies temporal reasoning, larger evidence regions, and multi-step calculation as major bottlenecks. FiT-QA provides a practical resource for studying evidence selection and document-structured reasoning in agricultural visual document QA.
\end{abstract}

\section{Introduction}
Crop calendars are practical documents for agricultural work planning.
They summarize when to sow, fertilize, control pests, and harvest, often for a specific crop and region.
In Japan, such calendars are commonly published as PDF documents by Japan Agricultural Cooperatives, local governments, and related organizations.
For agricultural extension and advisory settings, the ability to answer questions from these documents would help practitioners quickly find relevant timing, operations, and conditions.

This use case is challenging because crop calendars are not ordinary prose documents.
Tables, notes, diagrams, photos, and dense text are often interleaved, and the answer to a question may depend on how several parts of a page relate to each other.
Readers must interpret temporal expressions such as early, middle, and late parts of a month, follow conditional branches, and combine quantities or durations with crop operations.
As a result, simply converting the page to OCR text and reading it as a linear sequence does not provide enough structure for reliable evidence grounding or answer generation.
Although FiT-QA focuses on Japanese crop calendars, this document type is also a representative case of visually structured procedural documents, where schedules, conditions, quantities, and domain-specific operations must be interpreted together.
This makes the setting relevant to broader questions about layout-grounded and temporally grounded document understanding.

FiT-QA is situated at the intersection of text-rich document QA, structured visual reasoning, and agricultural multimodal evaluation.
Text-rich and document VQA resources such as TextVQA~\cite{textvqa}, DocVQA~\cite{docvqa}, JDocQA~\cite{jdocqa}, and DUDE~\cite{dude} evaluate reading and layout-grounded QA, while chart and table benchmarks such as PlotQA~\cite{plotqa}, ChartQA~\cite{chartqa}, and TAT-QA~\cite{tatqa} emphasize arithmetic and comparative reasoning.
Modeling work has also advanced layout-aware and OCR-free document understanding through LayoutLM~\cite{layoutlm}, Donut~\cite{donut}, and Pix2Struct~\cite{pix2struct}.
In agriculture, recent resources such as AgMMU~\cite{agmmu}, MIRAGE~\cite{mirage}, AgroCoT~\cite{agrocot}, and AgriGPT-VL~\cite{agrigptvl} broaden multimodal evaluation toward domain-specific knowledge and reasoning.
However, existing resources do not specifically evaluate Japanese crop-calendar pages where time expressions, procedural schedules, tabular or visual marks, and evidence regions must be handled together.

We address this gap with FiT-QA (Figures and Tables Question Answering), an image-grounded visual question answering resource for crop-calendar images.
The central design choice in FiT-QA is to separate two abilities that are often mixed in document QA evaluation.
\textbf{easy-QA} targets localized reading from the page, while \textbf{difficult-QA} requires referring to and integrating multiple regions in the same document image.
The dataset includes 1,941 QA pairs in total: 931 easy-QA pairs and 1,010 difficult-QA pairs over 655 page images from 609 crop-calendar documents.
Each item is also linked to evidence regions, which allows model outputs to be interpreted in relation to the document layout rather than only as final strings.

This design supports more than aggregate ranking.
It can support evidence selection, question answering, model comparison, and future model development, while also providing a controlled way to examine why current VLMs fail on agricultural documents.
The paper therefore combines dataset construction with diagnostic evaluation: we describe how the resource is built, evaluate strong general-purpose VLMs, and analyze how reasoning attributes, answer types, evidence characteristics, and evaluation reliability shape the observed failures.

Our contributions are as follows.
\begin{itemize}
\item We construct and release FiT-QA,\footnote{\url{https://github.com/ntcir-dagri/DAGRI-Dataset-FormalRun}} a crop-calendar visual question answering dataset and evaluation resource with 1,941 QA pairs for 655 page images, metadata and download/generation scripts for source documents, and evidence grounding.
\item We introduce an easy/difficult design that separates localized reading from multi-region reasoning, using scalable generation and revision for easy-QA and guideline-based manual authoring for difficult-QA.
\item We provide human-evaluated VLM baselines and diagnostic analyses by difficulty, reasoning attribute, answer type, evidence span, model complementarity, and judge reliability.
\end{itemize}

\section{Related Work}
\subsection{Text-Rich and Document VQA}
Text-rich VQA benchmarks such as TextVQA~\cite{textvqa}, ST-VQA~\cite{stvqa}, and OCR-VQA~\cite{ocrvqa} established the need to jointly interpret visual content and embedded text.
Document VQA then moved this problem toward scanned or born-digital pages: DocVQA~\cite{docvqa} and InfographicVQA~\cite{infographicvqa} evaluate layout-grounded question answering over document images, and DUDE~\cite{dude} broadens this direction to heterogeneous real-world documents.
JDocQA~\cite{jdocqa} is closest to FiT-QA in language and modality because it targets Japanese document QA with answer-clue boxes.
FiT-QA builds on this line of work but focuses on crop-calendar schedules and explicitly contrasts localized reading with multi-region reasoning.

\subsection{Chart, Table, and Document Reasoning}
Crop-calendar questions also resemble structured visual reasoning because users often compare periods, count operations, or compute durations.
Chart-oriented benchmarks such as PlotQA~\cite{plotqa} and ChartQA~\cite{chartqa} emphasize arithmetic and comparative reasoning, and table QA resources such as TAT-QA~\cite{tatqa} test numerical reasoning over tabular and textual content.
On the modeling side, layout-aware pretraining represented by LayoutLM~\cite{layoutlm} and OCR-free or visually situated image-to-text approaches such as Donut~\cite{donut} and Pix2Struct~\cite{pix2struct} have advanced document understanding.
FiT-QA differs from these settings by combining Japanese visual documents, procedural schedules, temporal expressions, quantities, conditional instructions, and evidence-grounded multi-region reasoning in a single practical genre.

\subsection{Agricultural Multimodal Resources}
Agricultural multimodal resources such as AgMMU~\cite{agmmu}, MIRAGE~\cite{mirage}, AgroCoT~\cite{agrocot}, and AgriGPT-VL~\cite{agrigptvl} broaden VLM evaluation toward agricultural knowledge, visual diagnosis, expert consultation, and domain-specific reasoning.
These resources establish agriculture as an important application domain for multimodal evaluation, but they do not specifically target Japanese crop-calendar PDF pages with evidence regions and an explicit easy/difficult contrast.
FiT-QA complements them by providing a unified format in which localized reading, multi-step schedule reasoning, and evidence-grounded analysis can be compared within one practical document genre.

\section{The FiT-QA Dataset}
\subsection{Design Principles}
We first describe the data design and annotation process.
FiT-QA is designed for both practical crop-calendar QA and controlled model comparison.
Each item consists of a crop-calendar image and a question, and the expected answer is a short phrase.
This format keeps the task close to real document use while reducing ambiguity in evaluation.
The easy-QA and difficult-QA subsets separate localized reading from multi-region integrated reasoning.
Every QA instance also includes evidence bounding boxes, so the dataset supports not only answer scoring but also analysis of whether failures arise from evidence selection, layout interpretation, or reasoning.

\subsection{Collection, Licensing, and Quality Control}
We collected public-facing Japanese crop-calendar PDFs from agricultural cooperatives, local governments, and related agricultural organizations.
Documents were included when they contained explicit crop schedules with temporal labels and crop operations; pages without calendar information, unusable renderings, or duplicate page images were excluded from QA construction.
From 787 rendered page images from 737 source documents, 655 images from 609 documents contain valid QA annotations.
The metadata records document identifiers, page indices, rendered image dimensions, source organization when available, region names when available, crop categories, and stable page-level file names.
The public task package releases QA annotations, evidence boxes, metadata, model outputs, evaluation scripts, and a download/generation workflow; source images are regenerated through this workflow rather than redistributed directly in the repository, and their use remains subject to the terms of the original providers.
If a source document becomes unavailable or a provider requests removal, the corresponding metadata and annotations can be updated without treating the original image as unrestricted redistributable content.

Three Japanese-reading annotators post-edited easy-QA items, and six annotators authored difficult-QA items under a shared written guideline.
For both subsets, annotators drew rectangular evidence regions in CVAT around the visible image regions needed to justify the answer; multi-region questions may use boxes spanning rows, columns, notes, or visual marks.
QA items were checked during construction for image-grounded answerability, concise answer format, unsupported external knowledge, and consistency between the question and expected answer.
Reasoning tags for difficult-QA were assigned during manual authoring.
We do not use duplicate authorship of the same page as a quality metric: QA creation is open-ended, and annotators are intentionally allowed to choose which visible parts of a crop calendar to ask about under the constraint of producing three QA pairs per image.
The agreement analysis in Section~\ref{sec:error_analysis} therefore evaluates human reliability for model-output scoring rather than independent double annotation of QA construction.

\subsection{Constructing easy-QA: Automatic Generation and Manual Revision}
easy-QA is designed to evaluate basic reading ability for crop calendars.
To obtain enough coverage without sacrificing quality, we combine automatic generation with manual revision.
The construction procedure has four steps.
\begin{enumerate}
\item We convert collected crop-calendar PDFs into page-level PNG images while preserving layouts containing tables, figures, and notes.
\item For each page image, we use Qwen3-VL-8B~\cite{qwen3vl}\footnote{\url{https://huggingface.co/Qwen/Qwen3-VL-8B-Instruct}} to generate a content description. In preliminary experiments, we also tested DeepSeek-OCR~\cite{deepseekocr} and PaddleOCR-VL~\cite{paddleocrvl}, but did not adopt them because Japanese text corruption and missing descriptions were relatively frequent. The Qwen3-VL-8B draft-generation step is separate from model evaluation; all evaluated systems receive only the final page image and question.
\item We provide the image and its content description to the same model and automatically generate three QA pairs per page. Answers are constrained to short phrases to reduce bias in later LLM-as-a-judge evaluation, where unnecessarily verbose answers could otherwise be favored.
\item We review and revise the automatically generated QA pairs in CVAT\footnote{\url{https://github.com/cvat-ai/cvat}} and annotate evidence regions with bounding boxes. The revision criteria are (i) answer conciseness, (ii) consistency between the question and the required answer format, and (iii) grounding in facts directly visible in the image.
\end{enumerate}
For quality control, we retain both the final QA pairs and the draft QA pairs produced by automatic generation.
The automatic pipeline creates 900 draft slots, corresponding to three draft QA pairs for each of 300 easy-QA images.
Among 897 automatically generated items whose provenance can be traced, 79.9\% were accepted without revision and 20.1\% were revised; the remaining three draft slots lacked traceable draft metadata and are excluded from this edit-rate denominator.
We further added 31 QA pairs manually, resulting in 931 easy-QA pairs over 300 images.

\subsection{Constructing difficult-QA from Scratch}
Unlike easy-QA, difficult-QA is not produced by revising automatically generated QA pairs.
Instead, all questions are manually authored from scratch.
This choice reflects the goal of difficult-QA: the questions should require multi-region reasoning rather than direct extraction.
Annotators follow a shared written guideline and discuss the criteria before annotation.
The guideline emphasizes practically meaningful crop-calendar questions while requiring each answer to remain concise and traceable to the image.
During authoring and review, questions, answers, and evidence regions are checked for answerability from the image, absence of unsupported external knowledge, and consistency with the short-answer format; ambiguous items are revised or excluded rather than retained.

In this setting, a question cannot be solved by extraction alone when copying a single statement or a single region from the crop calendar is insufficient.
Typical questions require (i) combining multiple rows, columns, or notes, (ii) computing from dates, counts, or quantities, or (iii) filtering by conditions before aggregation or comparison.

We follow the following operational rules when authoring difficult-QA.
\begin{itemize}
\item Questions may be long and conditional, but answers are standardized as numbers or short phrases, such as ``three times,'' ``mid-July,'' or ``approximately 30 days.'' As in easy-QA, this reduces the bias that verbose answers may receive higher LLM-as-a-judge scores.
\item Evidence must be present in the crop-calendar image and logically traceable. Ambiguous expressions such as ``many'' or ``busy'' are avoided.
\item General common sense and basic agricultural knowledge, such as month ordering or common units, may be used when needed, but specialized, region-specific, or external-source knowledge is not allowed.
\item Document images that do not contain calendar information are excluded.
\end{itemize}

Each difficult-QA item is annotated with one or more reasoning attribute tags.
The six reasoning tags are comparison, counting, filtering, logical conditional, math, and temporal.
These tags correspond to recurring operations in crop-calendar use, such as comparing work periods, filtering operations under conditions, counting events, and computing durations or quantities.
We do not use a separate \textit{multi-hop} tag because the difficult-QA construction procedure itself targets multi-step or multi-region reasoning.
The labels are multi-label, so counts can sum to more than the number of difficult-QA items: 330 for \textit{temporal}, 272 for \textit{math}, 250 for \textit{logical conditional}, 197 for \textit{comparison}, 175 for \textit{filtering}, and 166 for \textit{counting}.
Among difficult-QA items, 659 have one active reasoning tag, 304 have two, 37 have three, 3 have four, and 7 have no active tag because they require multi-region interpretation but no single predefined operation dominates.
The most frequent co-occurrence is between \textit{math} and \textit{temporal} reasoning (156 items; Jaccard index 0.350), reflecting questions that combine schedule interpretation with quantities or durations.
All 931 easy-QA items are labeled \textit{extractable} because they primarily involve single-region extraction and reading.

\subsection{Dataset Statistics}
The dataset contains 1,941 QA pairs, 655 page images, and 609 crop-calendar documents.
Table~\ref{tab:data_breakdown} shows the breakdown by difficulty.
Compared with easy-QA, difficult-QA is designed to require more reasoning steps per question.

\begin{table}[t]
\centering
\scriptsize
\begin{tabular}{lrrr}
\hline
Difficulty & Images & Documents & QA \\
\hline
easy & 300 & 256 & 931 \\
\hline
difficult & 355 & 353 & 1010 \\
\hline
all & 655 & 609 & 1941 \\
\hline
\end{tabular}
\caption{Breakdown of FiT-QA by difficulty.}
\label{tab:data_breakdown}
\end{table}

Beyond the easy/difficult distinction, the corpus covers diverse agricultural sources: 150 creator organizations, 133 region names, and 132 primary crops are observed in the metadata.
This breadth is important because crop calendars vary substantially by issuing organization, region, crop, notation style, and page layout.
The answer types also reflect crop-calendar use: date or period answers are the largest group (809 QA pairs, 41.7\%), followed by numeric quantities (525 QA pairs, 27.1\%).

\subsection{Task Definition}
Each sample consists of an image, a question $Q$, and a gold answer $A$.
At inference time, the model receives only the image and $Q$; $A$ is not provided.
The output format is standardized as a short phrase, with comma-separated lists allowed only when needed.
All questions and gold answers are written in Japanese.
Examples in this paper are translated into English for readability, while inference and evaluation use the original Japanese QA text.

\subsection{Data, Code, and License Statement}
FiT-QA is released as part of NTCIR-19 DAGRI\footnote{\url{https://sites.google.com/view/dagri/}} Subtask 3~\cite{dagri}, and the task data are distributed through the DAGRI GitHub organization.\footnote{\url{https://github.com/ntcir-dagri}}
The release includes QA annotations, evidence bounding boxes, metadata, model predictions, human and judge labels, and evaluation scripts.
It also documents preprocessing, prompting, scoring, annotation guidelines, and license information for the released annotation and code files.
The source crop-calendar documents are public-facing agricultural materials, but source-image access and redistribution remain subject to the terms of the original document providers.
The annotations and code are therefore the primary redistributable artifacts; source metadata and generation instructions support image reconstruction where permitted.
Together, these materials are intended to make the resource reproducible and useful for method development as well as analysis.
The two subsets support different uses: easy-QA is suitable for measuring localized reading ability, while difficult-QA is suitable for evaluating multi-region integrated reasoning and evidence-based error analysis.
This paper analyzes the annotated FiT-QA resource to characterize dataset behavior and model errors.

\section{Experimental Setup}
Having defined the dataset, we next evaluate current general-purpose VLMs under a controlled image-grounded QA setting.
Human evaluation is used as the primary metric because surface-form variation is common in short agricultural answers.

\subsection{Evaluated Models}
We evaluate three models, referred to as GPT-5.5, Gemini, and Qwen.
The exact provider/model identifiers are \nolinkurl{gpt-5.5},\footnote{\url{https://developers.openai.com/api/docs/models/gpt-5.5}} \nolinkurl{gemini-3.1-pro-preview},\footnote{\url{https://ai.google.dev/gemini-api/docs/models}} and \nolinkurl{Qwen/Qwen3.6-35B-A3B},\footnote{\url{https://huggingface.co/Qwen/Qwen3.6-35B-A3B}} respectively.

\subsection{Inference Settings}
All QA inference runs use the original unprocessed page image and the question text only; evidence bounding boxes are not provided to the model.
The same rendered PNG files are passed to each model without OCR text, crops, metadata, additional compression, or script-side resizing, although provider-side image handling may differ.
These released PNGs, rather than model-specific PDF renderings at inference time, define the canonical visual inputs for reproducibility.
Rendered page dimensions are stored per item; in the current release, median width and height are both 1,755 pixels, with ranges of 1,125--5,343 and 1,125--4,967 pixels, respectively.
All models are evaluated in May 2026, and failed API calls are retried up to three times.
We set temperature to 0.0.
The maximum output length is 1024 tokens for GPT-5.5 and Gemini and 256 tokens for Qwen; GPT-5.5 uses high image detail and no reasoning effort, Gemini is run with thinking turned off, and Qwen is run with thinking disabled.
The system prompt instructs the model to answer using only the image, to output a short phrase or single word rather than a sentence, and to separate multiple answer elements with an ideographic comma; the exact prompt is included in the released scripts.
As a diagnostic text-only baseline, we also run Gemini with the question and Tesseract OCR~\cite{tesseract} text (\texttt{jpn+eng}, PSM 6), without the image or evidence boxes.
This baseline is evaluated with a Gemini judge rather than human labels, so it is used only as a diagnostic test of whether linearized OCR text is sufficient and is not directly comparable to the human-evaluated VLM rows.
Two of its outputs were invalid because of OCR or Gemini errors and are excluded, leaving $n=1{,}936$ scored outputs.

\subsection{Evaluation Metrics}
We use human evaluation as the primary metric.
Human labels are \texttt{correct}, \texttt{partial}, \texttt{incorrect}, and \texttt{deferred}; deferred labels are treated as missing.
Scores are mapped to \texttt{correct}=1, \texttt{partial}=0.5, and \texttt{incorrect}=0.
Each model output is labeled independently by two human evaluators, and the item-level human score is the mean of the two evaluators' mapped scores.
Items with at least one non-deferred human label are used for model-performance estimates, and confidence intervals are non-parametric bootstrap 95\% intervals.
The evaluators score each model output using the source image, question, gold answer, model answer, and evidence box; exact string matches are automatically marked correct before manual review, and ambiguous or insufficiently grounded cases can be deferred.
Deferred labels are concentrated in easy-QA and mainly reflect borderline normalization cases such as unit, spacing, or range-format variants; they are excluded from score denominators, and the scored $n$ is reported explicitly.
Appendix~\ref{app:deferred} reports a sensitivity analysis in which deferred labels are instead treated as partial or incorrect.
Motivated by prior work on LLM-as-a-judge evaluation~\cite{zheng2023llmjudge}, we additionally analyze judge reliability as a secondary analysis rather than as the primary metric: GPT-5.5, Gemini, and Qwen judge each prediction in text-only and image-plus-text modes.
For each mode, the three judge labels are combined by majority vote; if all three labels differ, we choose the label closest to the mean judge score.
The final judge label then aggregates the text-only and image-plus-text majorities using the same score-based tie rule.
The judge prompt includes the evaluated-system label, self-judge pairs are retained, and judge inputs do not include evidence boxes.
Over all predictions, normalized exact-match rates are 51.3\%, 38.3\%, and 39.5\% for Gemini, GPT-5.5, and Qwen, respectively, substantially below their human correct rates.
\begin{itemize}
\item \textbf{Human score}: We report the mean mapped score and the human correct, partial, and incorrect rates.
\item \textbf{LLM-as-a-judge alignment}: GPT-5.5, Gemini, and Qwen are used as judges with text-only and image-plus-text inputs. We report agreement, Cohen's $\kappa$, and score correlation with human evaluation.
\end{itemize}

\section{Results}
\subsection{Performance Gap Between easy-QA and difficult-QA}
Tables~\ref{tab:human_overall} and~\ref{tab:human_difficulty} show human-evaluated VLM performance and a diagnostic OCR-text baseline.
The results validate the easy/difficult design: the gap between easy-QA and difficult-QA is large and consistent across all models.

\begin{table}[t]
\centering
\scriptsize
\setlength{\tabcolsep}{2.5pt}
\begin{tabular}{lrrrr}
\hline
Model & $n$ & Score & Correct & Incorrect \\
\hline
Gemini & 1841 & 0.756 [0.737, 0.775] & 74.3\% & 23.1\% \\
GPT-5.5 & 1838 & 0.650 [0.629, 0.671] & 63.6\% & 33.7\% \\
Qwen & 1851 & 0.603 [0.581, 0.625] & 58.7\% & 38.1\% \\
OCR+Gemini & 1936 & 0.384 [0.362, 0.405] & 37.0\% & 60.3\% \\
\hline
\end{tabular}
\setlength{\tabcolsep}{6pt}
\caption{Overall model performance. VLM rows are human-evaluated; OCR+Gemini is a diagnostic text-only baseline scored with Gemini judge labels and is not directly comparable. Score is the mean of \texttt{correct}=1, \texttt{partial}=0.5, and \texttt{incorrect}=0, with 95\% bootstrap confidence intervals.}
\label{tab:human_overall}
\end{table}

\begin{table}[t]
\centering
\scriptsize
\setlength{\tabcolsep}{3pt}
\begin{tabular}{lcccc}
\hline
Model & \shortstack{easy\\score} & \shortstack{easy\\correct} & \shortstack{difficult\\score} & \shortstack{difficult\\correct} \\
\hline
Gemini & 0.909 & 90.0\% & 0.629 & 61.3\% \\
GPT-5.5 & 0.894 & 88.2\% & 0.449 & 43.5\% \\
Qwen & 0.861 & 84.2\% & 0.388 & 37.5\% \\
OCR+Gemini & 0.518 & 50.0\% & 0.261 & 25.1\% \\
\hline
\end{tabular}
\setlength{\tabcolsep}{6pt}
\caption{Performance by difficulty. VLM rows are human-evaluated; OCR+Gemini is a diagnostic, judge-scored text-only baseline over 926 easy-QA and 1,010 difficult-QA outputs.}
\label{tab:human_difficulty}
\end{table}

On easy-QA, mean scores range from 0.861 to 0.909, and correct rates range from 84.2\% to 90.0\%.
This shows that current VLMs can often handle localized reading from crop-calendar pages.
On difficult-QA, however, mean scores fall to 0.388--0.629 and correct rates to 37.5\%--61.3\%, indicating that multi-region reasoning remains unreliable.
The OCR+Gemini baseline is much lower, with a judge score of 0.384 overall and 0.261 on difficult-QA.
Because this row is judge-scored and uses only one OCR configuration, it should be read as a diagnostic sanity check rather than a direct human-evaluated comparison.
Still, 35.6\% of its outputs are \texttt{unknown}, suggesting that linearized OCR text in this simple setup loses crucial layout and visual information from dense crop-calendar pages.
This gap is not explained only by answer format or output length: in an item-level OLS analysis with QA-level clustered bootstrap intervals, the difficult-QA indicator remains strongly negative after controlling for model, answer type, reasoning tags, log evidence-region area, question length, and answer length (coefficient $-0.273$, 95\% CI [$-0.334$, $-0.214$]).
Gemini performs best overall.
In paired comparisons over 1,794 complete QA items, Gemini outperforms GPT-5.5 by 0.108 mean score (95\% CI [0.088, 0.130], Holm-adjusted $p=1.76\times10^{-20}$) and Qwen by 0.159 (95\% CI [0.138, 0.181], Holm-adjusted $p=4.79\times10^{-43}$).
Although a Qwen-family model is used for easy-QA draft generation, Qwen is not the best evaluated model, which suggests that draft provenance alone does not explain the observed easy-QA performance.

The models are not merely ordered by a single shared error pattern.
On the complete-case subset used for oracle analysis, an oracle that selects the best answer among the three systems would raise the mean score from the best single-model score of 0.749 to 0.841 overall.
On difficult-QA, the oracle score rises from 0.629 to 0.755; only 21.4\% of difficult-QA items are answered correctly by all three models, while 26.4\% are answered correctly by none.
The oracle result suggests that the benchmark exposes both shared bottlenecks and complementary model behavior.

\subsection{Difficulty by Reasoning Attribute}
Table~\ref{tab:attr_difficult} breaks down difficult-QA by reasoning attribute.
\textit{Comparison} questions are relatively easier, whereas \textit{math}, \textit{temporal}, and \textit{filtering} questions are more difficult.
This pattern suggests that models struggle most when they must first identify the relevant targets, then apply conditions or calculations while preserving the structure of the page.
The same adjusted analysis supports this interpretation: \textit{math}, \textit{filtering}, and \textit{temporal} tags remain negatively associated with human score, while \textit{comparison} is positively associated; all four confidence intervals exclude zero.

\begin{table}[t]
\centering
\scriptsize
\begin{tabular}{lrrrr}
\hline
Attribute & $n$ & Gemini & GPT-5.5 & Qwen \\
\hline
comparison & 197 & 0.831 & 0.622 & 0.548 \\
counting & 166 & 0.645 & 0.437 & 0.407 \\
filtering & 175 & 0.543 & 0.326 & 0.340 \\
logical cond. & 250 & 0.718 & 0.454 & 0.410 \\
math & 272 & 0.489 & 0.328 & 0.210 \\
temporal & 330 & 0.495 & 0.372 & 0.285 \\
\hline
\end{tabular}
\caption{Mean human score by difficult-QA reasoning attribute. Labels are multi-label, so counts can overlap.}
\label{tab:attr_difficult}
\end{table}

\subsection{Difficulty by Answer Type}
Answer-type analysis shows that temporal grounding is a major source of difficulty.
Date or period answers are the largest answer type, but their mean human scores are only 0.672, 0.586, and 0.527 for Gemini, GPT-5.5, and Qwen, respectively.
By contrast, short-entity answers score 0.896, 0.767, and 0.703, and numeric-quantity answers score 0.770, 0.657, and 0.644.
Thus, crop-calendar QA is not simply entity extraction.
The hardest cases often require interpreting agricultural schedules and Japanese temporal expressions in context.
Crossing reasoning attributes with answer types localizes the bottleneck further: among cells with at least 25 QA items, the lowest mean scores are for \textit{math} questions with date or period answers (202 QA, 0.333), \textit{temporal} questions with date or period answers (286 QA, 0.365), and \textit{filtering} questions with numeric-quantity answers (110 QA, 0.389).

\section{Error Analysis and Discussion}
\label{sec:error_analysis}
\subsection{Human Agreement and Judge Reliability}
Because FiT-QA is intended as an evaluation resource, we first examine the reliability of the evaluation itself before interpreting model errors.
The human labels show high annotator consistency (Table~\ref{tab:judge_human_align}).
On the 5,445 answer items where both annotators gave non-deferred labels, exact agreement is 94.3\%, Cohen's $\kappa$ is 0.880, and quadratic weighted $\kappa$ is 0.932.
This reliability is not confined to easier items: exact human agreement is 94.1\% on difficult-QA and 94.7\% on easy-QA, and remains 92.5\% for \textit{temporal} items and 91.4\% for \textit{math} items.
LLM-as-a-judge is also strongly aligned with human labels when aggregated across judge modes, reaching 94.6\% label agreement and a score correlation of 0.965.
We attribute this high agreement partly to the short-answer design of FiT-QA: gold answers are intentionally concise, which reduces verbosity bias and makes many correct/incorrect distinctions relatively sharp.
Thus, the slightly higher aggregate judge agreement should be interpreted as consensus smoothing over constrained short-answer judgments, not as evidence that LLM judges are more reliable than human evaluators.
With-image majority judging is slightly more accurate than text-only majority judging overall, but the margin is small.
The remaining judge disagreements are mostly boundary cases involving partial credit: final-judge disagreement is 5.4\%, while false accepts and false rejects account for only 0.8\% and 0.5\% of items, respectively.
Judge errors are somewhat more frequent for \textit{math} and \textit{logical conditional} items (both 7.7\%) and for \textit{temporal} items (6.5\%), which are also central sources of model difficulty.

\begin{table}[t]
\centering
\scriptsize
\setlength{\tabcolsep}{2.5pt}
\begin{tabular}{lrrrr}
\hline
Setting & $n$ & Agreement & $\kappa$ & Corr. \\
\hline
Human--human & 5445 & 94.3\% & 0.880 & -- \\
Final judge & 5445 & 94.6\% & 0.891 & 0.965 \\
Image+text judge & 5445 & 94.5\% & 0.887 & 0.962 \\
Text-only judge & 5445 & 93.8\% & 0.873 & 0.958 \\
\hline
\end{tabular}
\setlength{\tabcolsep}{6pt}
\caption{Human agreement and LLM-as-a-judge alignment with human labels. Corr. is score correlation with human evaluation.}
\label{tab:judge_human_align}
\end{table}

\subsection{Evidence Span and Layout Complexity}
Evidence-region size is associated with model performance, but the pooled quartile pattern must be interpreted together with difficulty.
Across all items, the mean score averaged over the three models falls from 0.864 in the smallest evidence-area quartile to 0.510 in the largest.
Because easy-QA is concentrated in smaller boxes, Table~\ref{tab:bbox_by_difficulty} recomputes quartiles separately within easy-QA and difficult-QA.
Within easy-QA, the three-model mean falls from 0.960 in the smallest quartile to 0.867 in the largest, showing that local-reading questions become less stable when the evidence is less compact.
Within difficult-QA, scores remain low across all four evidence-area quartiles (0.472--0.505 averaged over models) and do not show a monotonic Q1--Q4 decline.
Evidence size is therefore a useful proxy for evidence-search burden, but it is not a complete explanation of the difficult-QA gap.
The adjusted OLS analysis is consistent with a residual area effect: a one-standard-deviation increase in log evidence-region area is associated with a $-0.029$ score change (95\% CI [$-0.045$, $-0.014$]) after controlling for model, difficulty, answer type, reasoning tags, and length features.
Output format also matters, but it does not explain away the reasoning gap.
Predictions with the same character length as the gold answer receive high mean scores (0.841, 0.765, and 0.742 for Gemini, GPT-5.5, and Qwen), whereas longer or shorter answers are much less reliable.
The correlation between absolute length difference and human score is negative for all three models ($-0.226$, $-0.106$, and $-0.092$), supporting the short-answer constraint while leaving substantial errors attributable to evidence selection and reasoning.

\subsection{Case-Level Failure Types}
\begin{figure}[!h]
\centering
\includegraphics[width=0.85\linewidth]{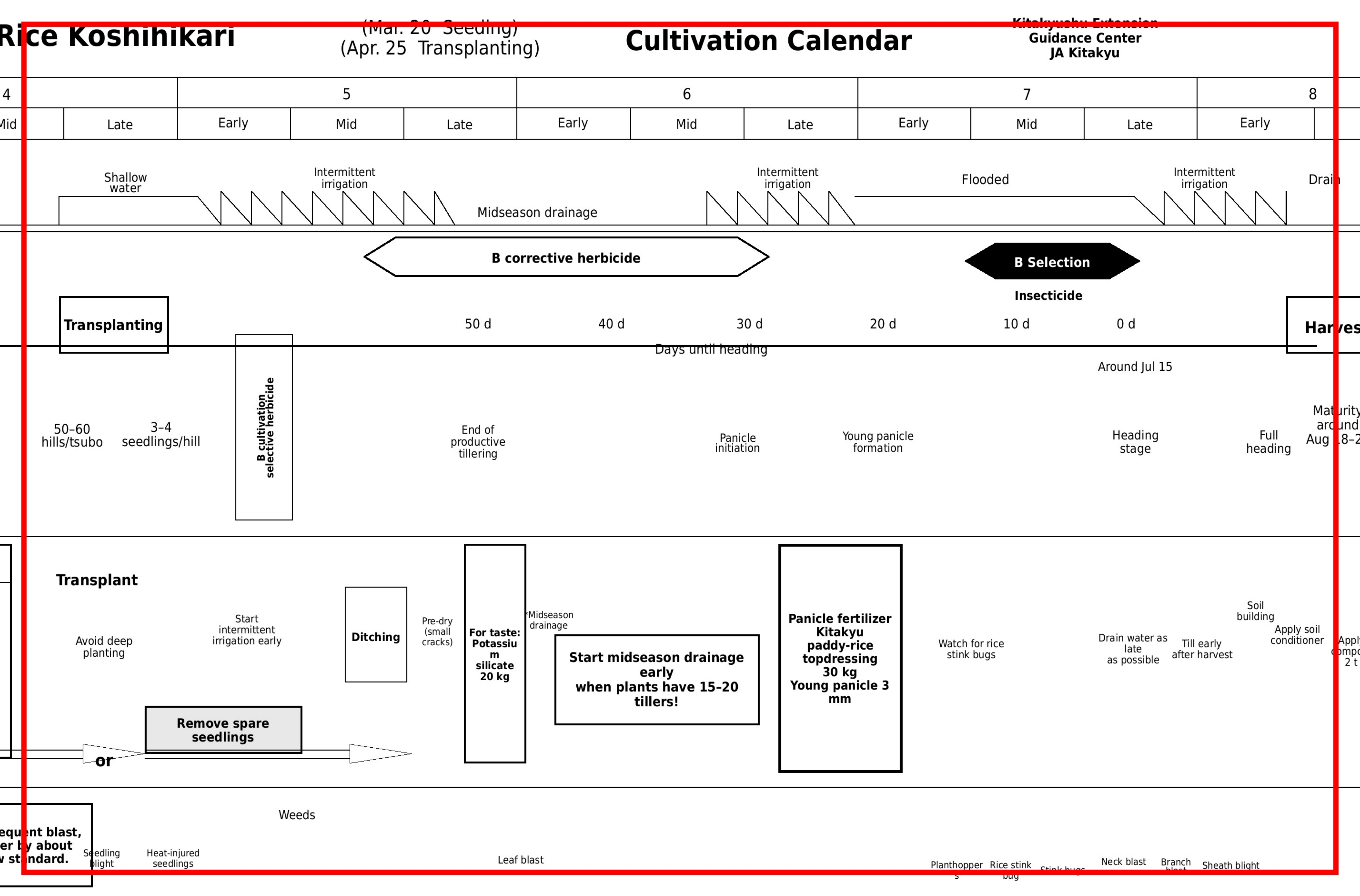}
\caption{Cropped case-study image with evidence bounding box; the original Japanese crop calendar was translated into English and redrawn by the authors. The difficult-QA item asks how many months elapse between soil building and transplanting; the gold answer is nine months, but all three evaluated models answer incorrectly.}
\label{fig:qa_failure_cases}
\end{figure}

Many errors are better characterized as failures to select or combine readable elements than as failures to read text at all.
Figure~\ref{fig:qa_failure_cases} shows a difficult-QA case in which all three systems fail on a math-temporal question.
The question asks how many months elapse between soil building and transplanting.
Although the relevant events are visible inside the evidence region, the models produce mutually different wrong answers: Gemini predicts eight months, GPT-5.5 predicts about one month, and Qwen predicts about four months, while the gold answer is nine months.
This example illustrates the main pattern behind the aggregate results: the page is readable, but solving the question requires preserving temporal correspondences across a wide visual schedule.

Although LLM-as-a-judge agrees well with human evaluation in aggregate, individual cases can still be overestimated or underestimated.
Error analysis should therefore be accompanied by manual inspection, especially for high-stakes agricultural use.
Manual inspection groups representative failures into five recurring types: confusing conditional branches, calculation and unit errors, evidence-region extraction failure, insufficient search in dense documents, and misreading visual patterns such as line styles, symbols, or visual series.
Taken together, these errors show a ``readable but not solvable'' phenomenon.
OCR-like reading ability and document-structured reasoning are distinct capabilities, and the latter remains the bottleneck for crop-calendar QA.

\section{Conclusion}
We presented FiT-QA, a Japanese crop-calendar VQA resource that separates localized reading (easy-QA) from multi-region integrated reasoning (difficult-QA) and links every item to evidence regions.
The resource contains 1,941 QA pairs over 655 page images from 609 documents and is released through NTCIR-19 DAGRI Subtask 3.

Human evaluation of three strong general-purpose VLMs shows that localized reading is largely within reach, with mean scores of 0.861--0.909 on easy-QA, whereas difficult-QA remains unreliable at 0.388--0.629.
The gap persists after controlling for answer type, reasoning tags, evidence-region area, and length features, and the lowest scores occur for questions that combine temporal interpretation with calculation or condition-based filtering.
A diagnostic OCR-text baseline falls well below the image-based systems, and the three VLMs make partly complementary errors, so the resource exposes both shared bottlenecks and model-specific weaknesses.
LLM-as-a-judge labels agree closely with human labels under the short-answer format, which makes judge-based scoring a practical secondary metric, although manual inspection remains necessary for individual cases.

Future work includes evaluating evidence localization directly with the released bounding boxes, testing layout-aware, retrieval-augmented, and fine-tuned systems, and extending the resource to other languages and document conventions.

\section*{Limitations}
FiT-QA focuses on Japanese crop-calendar images, so its findings may not directly generalize to crop calendars in other languages, countries, or document conventions.
The dataset is also smaller than broad-coverage document VQA datasets, and difficult-QA is intentionally constructed to emphasize multi-region reasoning rather than to mirror the full distribution of user questions in agricultural advisory practice.
Because source images are regenerated from public-facing documents rather than redistributed as unrestricted files, long-term access depends on the corresponding DAGRI release workflow and the continued availability or permitted use of the original sources.
Although the annotation guideline permits basic common sense and basic agricultural knowledge, the boundary between acceptable background knowledge and unsupported external knowledge can be ambiguous.
Our model comparison covers three strong general-purpose VLMs under a single prompt family and decoding configuration; beyond the diagnostic OCR+Gemini baseline, it does not exhaustively evaluate specialized agricultural models, fine-tuned models, retrieval-augmented systems, OCR-based pipelines, evidence-crop oracle settings, or alternative prompting strategies.
Although we provide evidence bounding boxes, this paper evaluates answer correctness and does not separately measure evidence localization accuracy.
For QA construction, we do not report duplicate-author agreement because authorship is open-ended: different annotators may legitimately select different regions of the same image when creating the required three QA pairs.
Reasoning tags are assigned during this construction process rather than through an independent adjudicated tagging study, and human scoring was not explicitly blinded to model identity; our agreement analysis is limited to human scoring of model outputs.
Finally, LLM-as-a-judge shows high agreement with human judgments under FiT-QA's concise-answer format, but it should not be treated as a complete replacement for human evaluation, especially for high-stakes agricultural decision support.

\section*{Ethical Considerations}
FiT-QA is intended as a resource for research and system development, not as a system for replacing agronomic expertise.
Models evaluated on this dataset can produce plausible but incorrect answers, and such errors could mislead users if deployed without evidence display and expert verification.
Applications built from this resource should therefore present supporting evidence, expose uncertainty where appropriate, and keep human experts in the decision loop.
The crop-calendar documents used in FiT-QA are public-facing agricultural materials, but redistribution and downstream use should still respect the terms and licenses of the original sources.
LLMs and VLMs are used for easy-QA draft generation, model inference, and judge analysis, but final dataset construction decisions and all claims in this paper remain the responsibility of the authors.

\bibliography{custom}

\appendix
\section{Evidence-Region Area by Difficulty}
\label{app:bbox_area}
Table~\ref{tab:bbox_by_difficulty} recomputes evidence-area quartiles separately for easy-QA and difficult-QA.
Scores use the same non-deferred human labels as the main evaluation.

\begin{table*}[t]
\centering
\scriptsize
\setlength{\tabcolsep}{4pt}
\begin{tabular}{llrllrrrr}
\hline
Subset & Q & QA $n$ & Area ratio & Scored $n$ & Gemini & GPT-5.5 & Qwen & Mean \\
\hline
easy & Q1 & 232 & 0.00007--0.00041 & 139/137/149 & 0.962 & 0.956 & 0.961 & 0.960 \\
easy & Q2 & 232 & 0.00041--0.00932 & 228/227/228 & 0.916 & 0.904 & 0.850 & 0.890 \\
easy & Q3 & 232 & 0.00932--0.02200 & 232/232/232 & 0.885 & 0.870 & 0.835 & 0.863 \\
easy & Q4 & 232 & 0.02206--0.31124 & 232/232/232 & 0.894 & 0.873 & 0.834 & 0.867 \\
difficult & Q1 & 253 & 0.00084--0.03128 & 253/253/253 & 0.606 & 0.474 & 0.434 & 0.505 \\
difficult & Q2 & 252 & 0.03130--0.06651 & 252/252/252 & 0.613 & 0.447 & 0.356 & 0.472 \\
difficult & Q3 & 252 & 0.06722--0.15240 & 252/252/252 & 0.643 & 0.429 & 0.404 & 0.492 \\
difficult & Q4 & 253 & 0.15254--0.92968 & 253/253/253 & 0.656 & 0.446 & 0.358 & 0.486 \\
\hline
\end{tabular}
\setlength{\tabcolsep}{6pt}
\caption{Mean human score by evidence-region area quartile within each difficulty level. QA $n$ is the bucket size before deferred-label exclusion; scored $n$ lists Gemini/GPT-5.5/Qwen non-deferred counts.}
\label{tab:bbox_by_difficulty}
\end{table*}

\section{Deferred-Label Sensitivity}
\label{app:deferred}
Table~\ref{tab:deferred_sensitivity} reports a sensitivity analysis for deferred human labels.
The main results exclude deferred labels from denominators.
The sensitivity analysis is computed at the level of individual evaluator labels: each deferred label is replaced by \texttt{partial} or \texttt{incorrect} before the two evaluators' scores are averaged, so its values cannot be derived from the item-level $n$ in Table~\ref{tab:human_overall}.
Treating deferred labels as partial or incorrect lowers easy-QA scores, but the easy/difficult gap and model ordering remain unchanged.

\begin{table}[ht]
\centering
\small
\setlength{\tabcolsep}{3pt}
\begin{tabular}{llrrr}
\hline
Subset & Model & Excl. & =partial & =incorrect \\
\hline
Overall & Gemini & 0.756 & 0.740 & 0.711 \\
Overall & GPT-5.5 & 0.650 & 0.639 & 0.610 \\
Overall & Qwen & 0.603 & 0.596 & 0.570 \\
Easy & Gemini & 0.909 & 0.859 & 0.799 \\
Easy & GPT-5.5 & 0.894 & 0.846 & 0.785 \\
Easy & Qwen & 0.861 & 0.822 & 0.768 \\
Difficult & Gemini & 0.629 & 0.630 & 0.629 \\
Difficult & GPT-5.5 & 0.449 & 0.449 & 0.449 \\
Difficult & Qwen & 0.388 & 0.388 & 0.388 \\
\hline
\end{tabular}
\setlength{\tabcolsep}{6pt}
\caption{Label-level sensitivity of mean human scores to the treatment of deferred labels. Excl.\ excludes deferred labels (main results); =partial and =incorrect replace each deferred label with \texttt{partial} or \texttt{incorrect}.}
\label{tab:deferred_sensitivity}
\end{table}

\end{document}